# FlowMoG: Fine-Scale Likelihood Calibration of Normalizing Flows for Unified Industrial Anomaly Detection

**Morteza Mahvelatishamsabadi[1], Alireza Mahvelati Shamsabadi[2], Sudong Lee[1,*]**

[1]Department of Industrial Engineering, University of Ulsan,
Ulsan 44610, Republic of Korea

[2]Department of Civil and Environmental Engineering, University of Ulsan,
Ulsan 44610, Republic of Korea

**[*] Corresponding author: Sudong Lee (sudonglee@ulsan.ac.kr)**

## Abstract

Unified industrial anomaly detection requires one model to distinguish defects from normal variation across multiple product categories. Small defects are particularly challenging because they may occupy only a few feature-map locations. We introduce FlowMoG, a normalizing-flow detector that combines hierarchical mixture-of-Gaussians modeling with fine-scale calibration of likelihood-derived anomaly scores. Building on HGAD, FlowMoG uses a compact residual coupling network, an image-reduced likelihood penalty, and product-conditioned rank calibration of local negative log-likelihoods. At inference, the model estimates the product identity and integrates calibrated evidence across feature resolutions. On BTAD, FlowMoG achieves 96.73 ± 0.21% image AUROC, 97.73 ± 0.06% pixel AUROC, and 88.45 ± 0.14% area under the per-region overlap curve (AUPRO) over five seeds, with 65% fewer trainable flow and prior parameters than HGAD. Relative to HGAD selected using synthetic defects on validation images (HGAD-Syn), macro image AUROC increases by 2.10 percentage points (paired 95% confidence interval: 1.14–3.06). The largest gain occurs on product 02, where image AUROC increases from 85.31% to 91.94% and AUPRO from 65.20% to 77.69%. Exchanging scoring rules without retraining reverses the relative performance of the two models: FlowMoG leads HGAD-Syn by 3.62 percentage points under calibrated scoring but trails it by 2.81 points under likelihood–entropy scoring, a 6.43-point interaction contrast. Reducing input resolution from 1024 to 256 pixels lowers AUPRO by 19.78 points, whereas the tested changes in coupling capacity have comparatively small effects on image AUROC. A modified FlowMoG configuration on VisA does not improve on HGAD-Syn. These results identify scoring-rule choice and spatial sampling as consequential factors in the evaluated BTAD setting.

## 1. Introduction

Industrial visual inspection must identify defects that may not be represented in the training data. In unsupervised anomaly detection, a model learns from defect-free images and identifies deviations at inference [1, 2, 3]. Maintaining a separate detector for each product increases training, storage, and maintenance costs. Unified anomaly detection addresses this problem by learning one model from normal images of multiple product categories [4, 5]. The central challenge is to distinguish genuine defects from normal variation across and within categories.

Normalizing flows provide a framework for modeling normal feature distributions with tractable likelihoods [6, 7, 8, 9, 10]. HGAD [5] uses a hierarchical Gaussian mixture to represent inter-product and intra-product variation in a shared latent space. We build on its encoder, multiresolution representation, and hierarchical prior. Two difficulties motivate our design. First, small defects can occupy only a fraction of a feature sampling cell after resizing, limiting the spatial evidence available to the flow. Second, the likelihood of normal features alone does not determine how accurately a detector ranks anomalies [11, 12]. Category-dependent score distributions have been documented in unified anomaly detection [13]; differences across feature levels can further complicate aggregation. Improving the fit to normal data during training need not improve defect discrimination. These observations raise a question for flow-based anomaly detection: how does the choice of anomaly-score construction affect discrimination for a fixed learned feature density? Comparisons using only each detector’s native scoring rule cannot separate differences in learned densities from differences in score construction.

We propose FlowMoG, a unified normalizing-flow detector built around local likelihood evidence. A compact residual conditioner maps encoder features to a hierarchical latent distribution, retaining exact local volume corrections in the feature-space density estimate. An image-reduced auxiliary likelihood penalty changes the allocation of gradient magnitudes across spatial locations during training. At inference, the model estimates the product identity, calibrates local negative log-likelihoods against normal references from the corresponding product and feature level, and fuses the two finest calibrated maps. The resulting map supports both defect localization and image-level detection.

On BTAD [14], FlowMoG achieves the highest image AUROC, pixel AUROC, and AUPRO among the flow-based configurations retrained in this study, with its largest gains over HGAD-Syn on product 02. A key finding is that exchanging anomaly-scoring rules between fixed trained models reverses their relative image-AUROC ranking, producing a 6.43-percentage-point change in the macro performance gap. We also find that reducing input resolution causes considerably larger performance losses than the tested changes in coupling capacity. Our main contributions are threefold:

1. A unified normalizing-flow design combining compact residual coupling, an image-reduced likelihood penalty, product routing without test-time labels, and product-conditioned rank calibration, while retaining HGAD’s hierarchical Gaussian prior.

2. A mathematical characterization of the image-reduced penalty and empirical rank transformation, including a variance bound on the penalty gap, a gradient comparison, and invariance to strictly increasing transformations within a fixed reference pool.

3. An empirical investigation of fine-scale discrimination on BTAD, including five matched-seed comparisons, severe ranking-error analysis, resolution and capacity ablations, and fixed-model cross-scoring. The results reveal a reversal in model ranking under exchanged scoring rules and quantify the relative sensitivity to spatial resolution and coupling capacity.

## 2. Related Work

**Flow-Based Anomaly Detection.** Coupling-based normalizing flows allow tractable likelihood estimation through invertible transformations with triangular Jacobians [9, 10]. DifferNet [6] models encoder features, whereas CFLOW-AD [7] uses positional conditioning to estimate local feature densities. FastFlow [15] applies two-dimensional flows to encoder features, and CS-Flow [16] and MSFlow [8] model features across scales. PyramidFlow [17] builds an invertible pyramid for high-resolution defect localization. A related approach, PaDiM [3], fits a Gaussian distribution at each patch position. These methods establish the relevance of multiscale spatial evidence and score aggregation. We examine how product-conditioned, level-specific likelihood calibration interacts with the learned flow.

**Unified Anomaly Detection.** UniAD [4] addresses the identical-shortcut problem in multi-class feature reconstruction. MambaAD [18] employs state-space decoders, and Dinomaly [19] and Dinomaly2 [13] exploit foundation-model features in reconstruction-based detectors. Among unified normalizing flows, HGAD [5] introduces a hierarchical Gaussian mixture to alleviate homogeneous latent mappings across products. VQ-Flow [20] learns latent concepts and patterns through hierarchical vector quantization without training category labels, whereas UniFlow [21] uses a visual adapter to adapt features for multi-class detection. FlowMoG uses product labels during normal-only training and infers them at inference. Antithetic Flow-Matching Residuals (AFR) [22] averages clean-feature predictions for opposite noise samples and scales residuals by channel-wise normal error statistics; ReFP-AD [23] learns a rectified-flow transport before fitting an energy-based model. These flow-matching approaches differ from the tractable change-of-variables density used here. FlowMoG extends HGAD by modifying the conditioner, training objective, product routing, and anomaly-score construction.

**Likelihood and Calibration.** Generative models may assign high likelihood to out-of-distribution samples [11], and normalizing flows may encode local correlations shared by distinct image distributions [12]. Prior work has addressed this problem through likelihood ratios that discount background statistics [24] and tests based on the typical set [25]. Outlier-score normalization has also been studied as a way to make heterogeneous detector outputs comparable [26]. Dinomaly2 [13] explicitly examines category-dependent score distributions and category-wise z-score standardization in inference-unified detection. Our contribution is the product- and level-conditioned calibration of local likelihood evidence in a unified flow, coupled with fixed-model exchanges of complete score constructions. Neither likelihood-based score transformation nor category-conditioned calibration is new in itself. Conformal outlier testing provides a related framework for reference ranks under exchangeability [27, 28]; our fused image scores are not conformal p-values and the empirical thresholds have no finite-sample false-alarm guarantee. Reuse of test observations during development may bias performance estimates [29, 30, 31].

# 3. Method

Given defect-free training images from a fixed set of labeled product categories, FlowMoG learns one unified detector. For a test image, it estimates the product category, assigns a continuous anomaly score to each spatial location, and produces an image-level anomaly score. Figure 1 illustrates the architecture. Table 1 distinguishes the components inherited from HGAD [5] from the modifications investigated in this work.

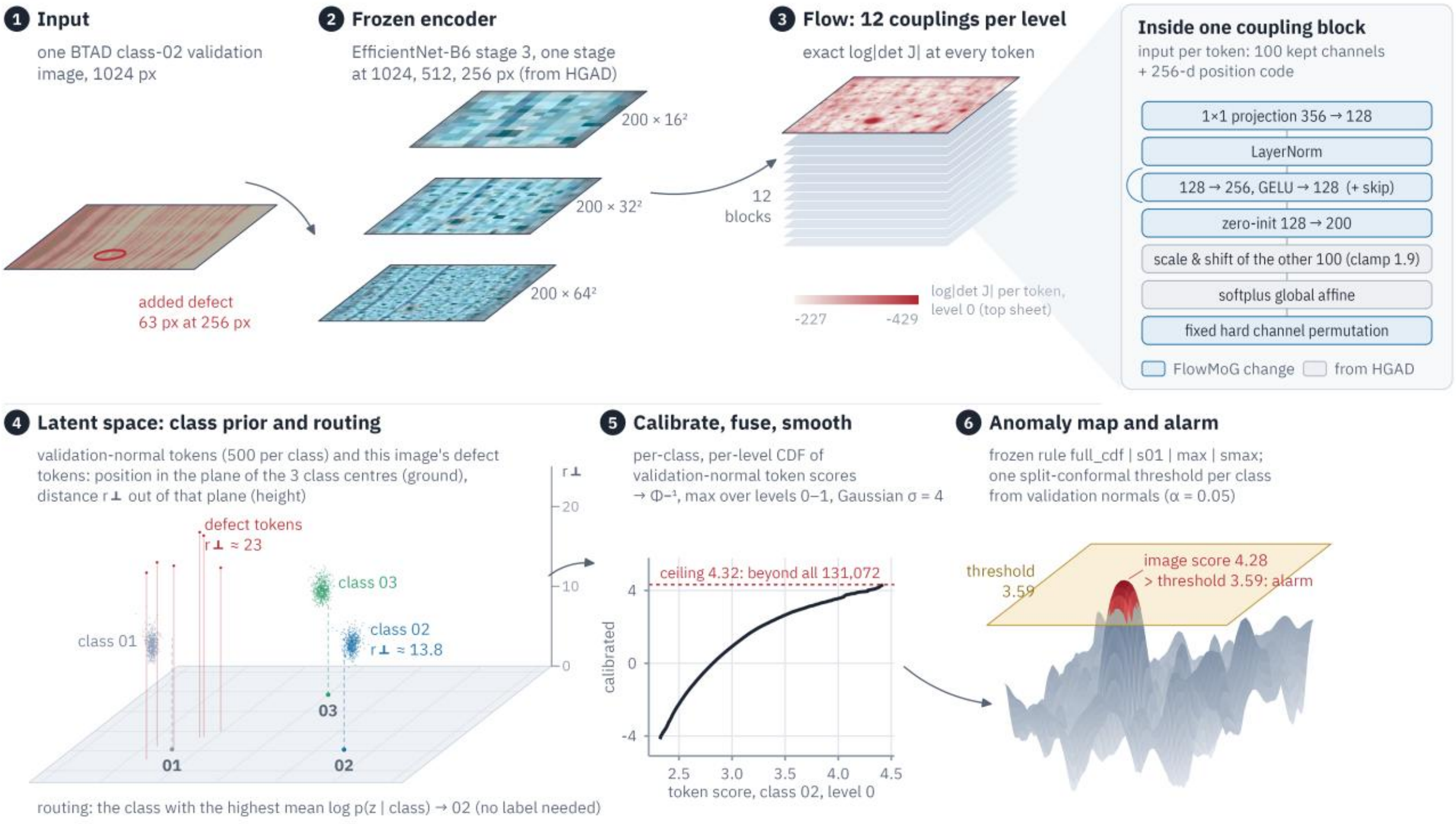

**Figure 1.** FlowMoG architecture. The example is a product-02 validation image with a synthetic defect (63 mask pixels at $256 \times 256$). Steps 1–2: a frozen EfficientNet-B6 extracts three feature grids. Step 3: independent pointwise flows use 12 coupling blocks per level and retain exact local log-determinants; the inset distinguishes the modified conditioner from inherited HGAD components. Step 4: class-conditional latent likelihoods route the image; the three-dimensional visualization projects the features onto the plane of the class centers and shows distances from that plane. Steps 5–6: normal-reference ranks are mapped to Gaussian quantiles, fused over levels 0–1, smoothed, and reduced to an image score. The threshold labeled split-conformal in the diagram is an empirical class-specific operating threshold (nominal $\alpha = 0.05$); the reuse of validation normals for checkpoint selection precludes the usual finite-sample guarantee. The illustrated image exceeds this threshold.

**Table 1.** Components shared with HGAD [5, 32] and modifications in FlowMoG.

| Component | HGAD [5, 32] | FlowMoG |
| --- | --- | --- |
| Encoder and input | EfficientNet-B6 (stage 3, frozen); 1024, 512, and 256 px | Same |
| Latent prior | Hierarchical Gaussian mixture per product (1 main center, 9 offsets) | Same (9) |
| Class-structure losses | Inter-class, mutual-information, entropy, and intra-class terms | Inherited; separation and consistency regularizers also included (11) |
| Coupling network | Two-layer MLP; 397,184 parameters per block | Residual pointwise MLP with zero-initialized output; 138,072 parameters per block (2)–(6) |
| Channel mixing | Fixed orthogonal rotation | Fixed channel permutation (6) |
| Log-determinant | Local terms from pointwise flow | Local terms retained for scoring and checked against total (7)–(8) |
| Likelihood penalty | Token-level softplus (12) | Image-reduced softplus (13) |
| Product at test time | True label (public implementation) | Inferred by likelihood routing (15) |
| Image score | Likelihood–entropy map, summed over levels, normalized with test-set maxima | Rank-calibrated map, two finest levels, pointwise maximum, smoothing, and maximum pooling (16)–(18) |
| Checkpoint | Repeated test evaluations in public training loop | Minimum validation NLL |
| Trainable flow and prior parameters | 14.32 M | 4.99 M |

## 3.1. Multiresolution Feature Representation

Following HGAD [5], a frozen EfficientNet-B6 [33] with Noisy Student weights [34] extracts 200-channel features from the same encoder stage (stride 16) at input resolutions of 1024, 512, and 256 pixels. Let $F_l \in \mathbb{R}^{C \times H_l \times W_l}$ denote the feature map at level $l \in \{0,1,2\}$, with $C = 200$. The corresponding spatial grids are $64 \times 64$, $32 \times 32$, and $16 \times 16$. Each level has a separate flow and prior. Adjacent locations at the finest level are separated by 16 input pixels; the encoder receptive fields extend beyond this sampling interval.

## 3.2. Residual Pointwise Affine Coupling

Consider an invertible mapping $z = f_\theta(v)$ from a local feature vector $v$ to its latent representation $z$. The change-of-variables formula gives the log-density of the feature under the model [9, 10]:

$$\log p_\theta(v) = \log p_Z\left(f_\theta(v)\right) + \log\left|\det D f_\theta(v)\right| \tag{1}$$

The latent log-density evaluates the transformed feature under the prior, and the log absolute determinant accounts for the local volume change induced by $f_\theta$.

At spatial position $q$, the input channels are split into $v_1$ and $v_2$. The conditioner takes the retained half $v_1$ and a fixed 256-dimensional sinusoidal positional encoding $P_q$. FlowMoG uses a projected residual multilayer perceptron with channel-wise layer normalization (LN). The initial projection is

$$h = W_{\text{in}}\left[v_1; P_q\right] + b_{\text{in}} \in \mathbb{R}^{128} \tag{2}$$

followed by a residual update,

$$\tilde{h} \leftarrow h + W_2 \text{GELU}(W_1 \text{LN}(h) + b_1) + b_2 \tag{3}$$

and a final projection to the scale and translation logits:

$$[a_s; a_t] = W_{\text{out}} \tilde{h} + b_{\text{out}}, \qquad W_{\text{out}} = 0,\ b_{\text{out}} = 0 \text{ at initialization} \tag{4}$$

Zero initialization of the output projection in (4) makes the affine coupling sub-transformation an identity at initialization, before the global affine transformation and channel permutation. The clamped log-scale $s$ and translation $t$ are

$$s = 1.9\tanh(0.1\, a_s), \qquad t = 0.1\, a_t \tag{5}$$

The complete block output is

$$y = \Pi([v_1;\, v_2 \odot e^s + t] \odot \rho + \beta) \tag{6}$$

where $\rho > 0$ and $\beta$ denote the learned global scale and translation, and $\Pi$ is a fixed channel permutation. HGAD uses a fixed orthogonal rotation. The conditioner processes each feature vector independently; its spatial context comes from the encoder and its position code. One FlowMoG coupling block has 138,072 trainable parameters, compared with 397,184 in the HGAD implementation (Appendix A). Across all three levels, the flow and prior contain 4.99 million parameters, approximately 65% fewer than HGAD’s 14.32 million, excluding the common frozen encoder.

## 3.3. Exact Local Density under a Hierarchical Prior

Each block in (6) acts independently across spatial positions. For the map $F_l$, the Jacobian of the flow is therefore block diagonal over spatial locations. Writing $T_l = H_l W_l$, its log absolute determinant is

$$\log|\det D f_\ell(F_\ell)| = \sum_{q=1}^{T_\ell} j_{\ell q} \tag{7}$$

where the local contribution at position $q$ sums the log-scales of the affine coupling and global affine transformations over 12 blocks:

$$j_{\ell q} = \sum_{b=1}^{12} \left( \sum_{c \in \mathcal{B}_b} s_{bqc} + \sum_{c=1}^{C} \log \rho_{bc} \right) \tag{8}$$

Here $\mathcal{B}_b$ denotes the transformed channels of block $b$. We retain $j_{lq}$ at each location. In the audited reference caches, their sum agrees with the full feature-map log absolute determinant to a relative discrepancy of at most $7.8 \times 10^{-7}$. A total determinant distributed uniformly over positions would preserve the map-level density but could alter local scores. The pointwise change-of-variables identity itself is inherited from the underlying flow formulation.

The hierarchical prior follows HGAD [5]. For product $k$ and level $l$, a main center $\mu_{lk}$ and nine offsets $\delta_{lkm}$, with $\delta_{lk0} = 0$, define a Gaussian mixture with weights $\omega_{lkm} \geq 0$ satisfying $\sum_{m=0}^{9} \omega_{lkm} = 1$:

$$p_\ell(z \mid k) = \sum_{m=0}^{9} \omega_{\ell km}\, \mathcal{N}(z;\, \mu_{\ell k} + \delta_{\ell km},\, I) \tag{9}$$

Assuming that the latent feature vectors at distinct positions factorize conditional on product identity, the feature-map log-density is

$$\log p_\theta(F_\ell \mid k) = \sum_q \left[ \log p_\ell(z_{\ell q} \mid k) + j_{\ell q} \right] \tag{10}$$

Equation (10) is exact under the stated feature-space model and its conditional factorization. It is not a likelihood of the original image pixels. The frozen encoder provides spatial context through its overlapping receptive fields, while the flow preserves the spatial indexing of the feature vectors. The local determinant is independent of the product index and therefore cancels in the routing comparison in Section 3.5 (Appendix B.1).

## 3.4. Learning Objective and the Image-Reduced Penalty

The learning objective retains HGAD’s inter-class likelihood loss $\mathcal{L}_g$, mutual-information term $\mathcal{L}_{mi}$, assignment entropy $\mathcal{L}_e$ and intra-class likelihood loss $\mathcal{L}_{intra}$ [5]. The training implementation [32] also includes an auxiliary softplus likelihood penalty $\mathcal{L}_z$; FlowMoG additionally uses separation and consistency regularizers $\mathcal{L}_{sep}$ and $\mathcal{L}_{cons}$:

$$\mathcal{L} = \mathcal{L}_g - 100\mathcal{L}_{\text{mi}} + \mathcal{L}_e + \mathbf{1}_{\{e \geq 2\}}(\mathcal{L}_{\text{intra}} + \mathcal{L}_z) + 0.05\mathcal{L}_{\text{sep}} + 0.05\mathcal{L}_{\text{cons}} \tag{11}$$

The inter-class likelihood fits the mixture of main centers. In (11), the mutual-information term is written in the maximization convention (its negative enters the minimized objective); it favors the labeled product’s posterior relative to its prior. The entropy term encourages concentrated assignments to main centers, and the intra-class likelihood fits the product-specific mixture. The separation regularizer penalizes proximity between main centers; the consistency regularizer penalizes disagreement between clean and Gaussian-perturbed feature transformations, using a detached clean target. The last two terms are auxiliary regularizers, each weighted by 0.05. Appendix A summarizes the training settings and the reference mathematical form of the inherited HGAD terms.

The indicator activates the intra-class likelihood and softplus penalty from meta-epoch $e = 2$.

Our modification to the auxiliary softplus term changes the reduction over spatial locations. Let $a_q$ be the channel-normalized conditional log-density (including the local determinant) at position $q$ in a feature map of $T$ positions. The token-level auxiliary penalty in the released HGAD implementation averages the nonlinear transformation of individual local log-densities:

$$\mathcal{L}_z^{\text{tok}} = \frac{1}{T} \sum_q \text{softplus}\left(-a_q\right) \tag{12}$$

FlowMoG instead evaluates the softplus at the mean log-density of the feature map:

$$\mathcal{L}_z^{\text{img}} = \text{softplus}\left(-\frac{1}{T} \sum_q a_q\right) \tag{13}$$

**Proposition 1**. For fixed local log-densities, $\mathcal{L}_z^{\text{img}} \leq \mathcal{L}_z^{\text{tok}}$, with equality if and only if all $a_q$ are equal. Let $\sigma$ denote the logistic function. Define $\overline{a} = T^{-1} \sum_q a_q$. The derivatives with respect to the local log-densities are

$$\frac{\partial \mathcal{L}_z^{\text{tok}}}{\partial a_q} = -\frac{\sigma(-a_q)}{T}, \qquad \frac{\partial \mathcal{L}_z^{\text{img}}}{\partial a_q} = -\frac{\sigma(-\overline{a})}{T} \tag{14}$$

**Proof**. Strict convexity of softplus gives the inequality and equality condition by Jensen’s inequality. Since $\text{softplus}(x) = \log(1 + e^x)$ has derivative $\sigma(x)$, the derivatives follow by the chain rule. ■

Equation (14) shows that the token-level penalty assigns a larger gradient magnitude to low-likelihood locations. The image-reduced penalty uses a common scalar multiplier $-\sigma(-\overline{a})/T$ for the derivatives with respect to all local log-densities. Thus, isolated low-likelihood normal locations receive less disproportionate weight from this auxiliary term. The full parameter gradient remains dependent on the derivatives of each local density and on the other losses in (11).

The second derivative of softplus is at most $1/4$. Consequently, the gap between the two penalties is bounded above by one eighth of the within-map variance of the local log-densities (Appendix B.2). The bound clarifies when the two reductions can differ; it does not imply that the actual gap increases monotonically with variance or guarantee better anomaly detection.

## 3.5. Product Routing without Labels

Product identity is unknown at inference. FlowMoG estimates it using the sum, across feature levels, of the mean channel-normalized conditional latent log-density:

$$\hat{k} = \underset{k}{\text{argmax}} \; \sum_\ell \frac{1}{C \, T_\ell} \sum_q \log p_\ell\left(z_{\ell q} \mid k\right) \tag{15}$$

The log-determinants in (10) do not depend on $k$ and cancel from the comparison. Equation (15) is a normalized multilevel routing score, not a joint probabilistic model of the entire image pyramid. The inferred product agrees with the ground-truth category for every test image in the reported BTAD experiments.

## 3.6. Rank-Calibrated Local Evidence

Define the local negative log-likelihood score $u_{lq} = -\left[\log p_l\left(z_{lq} \mid \hat{k}\right) + j_{lq}\right]/C$, where $\hat{k}$ is the inferred product. Let $R_{\hat{k}l}(u)$ count the normal-reference scores less than or equal to $u$ in a pool of $n_{\hat{k}l}$ scores from validation normals of that product and level. We transform the empirical rank to a finite normal quantile:

$$a_{\ell q} = \Phi^{-1}\left(\frac{R_{\hat{k}\ell}\left(u_{\ell q}\right) + 1}{n_{\hat{k}\ell} + 2}\right) \tag{16}$$

Here $\Phi$ is the standard normal cumulative distribution function. The endpoints of the rank transform are finite even for scores beyond the observed reference range. We fuse the calibrated maps from the two finest feature levels through a pointwise maximum and Gaussian smoothing:

$$A(x) = G_4 * \max\{U(a_0), U(a_1)\} \tag{17}$$

The operator $U$ resizes a map by bilinear interpolation to 256 × 256, and $G_4$ is a Gaussian filter with standard deviation four pixels at that resolution. The image score is the maximum of the smoothed anomaly map:

$$S(x) = \max_q A_q(x) \tag{18}$$

The calibration expresses local evidence relative to a normal reference population specific to the routed product and feature level. It is nondecreasing in the raw score within a reference pool, with ties when distinct scores occupy the same rank interval. Scores above the largest reference score share the upper quantile.

**Proposition 2**. Let $g$ be a strictly increasing transformation of the test score and all reference scores within a fixed product and feature level. The empirical rank and the calibrated score are invariant to $g$, as stated in (19). If a normal test-location score and its $n$ reference scores are exchangeable and almost surely distinct, the rank is discrete uniform on $\{0, \ldots, n\}$, and the calibrated score satisfies (20).

$$R_{\hat{k}\ell}\big(g(u)\big) = R_{\hat{k}\ell}(u), \qquad a_{\ell q}[g] = a_{\ell q} \tag{19}$$

$$\Pr\left\{a_{\ell q} \geq \Phi^{-1}\left(\frac{j+1}{n+2}\right)\right\} = \frac{n+1-j}{n+1}, \qquad j = 0,1,\ldots,n \tag{20}$$

This result establishes exact invariance to monotone rescaling within each fixed reference pool. Under the idealized exchangeability condition, the calibrated score has a discrete distribution with quantiles determined by the reference-pool size. Fused scores need not have a common null distribution: spatial dependence, the inferred routing, finite reference sizes and selection on validation observations affect their distribution. The rank transform enables comparisons of relative local evidence across levels without asserting exact calibration of the fused image score. Appendix B.3 gives the proof.

For an empirical operating threshold, we use the order-statistic rule motivated by split conformal prediction [27, 28]. For each inferred product, the threshold is the $\lceil (n+1)(1-\alpha) \rceil$-th smallest score among $n$ threshold-reference normals, with $\alpha = 0.05$; it is infinite if the index exceeds $n$. The checkpoint criterion also uses these validation normals. We therefore report the thresholds as empirical operating points without a finite-sample false-alarm guarantee (Appendix B.4). In the empirical alarm analysis, an image is flagged when its score reaches or exceeds the threshold; the idealized bound in Appendix B.4 concerns strict exceedance.

# 4. Experimental Setup

**Dataset.** BTAD [14] comprises three industrial product categories. We partition the official normal training set within each product into fitting and validation subsets (80/20), containing 1,439 and 360 images in total, respectively. The official test set contains 741 images: 451 normal and 290 defective (Figure 2). Product 02 contains 200 defective and 30 normal images. All reported reruns use the same fitting partition. Additional exploratory evaluation on VisA [35] is reported in Appendix C.

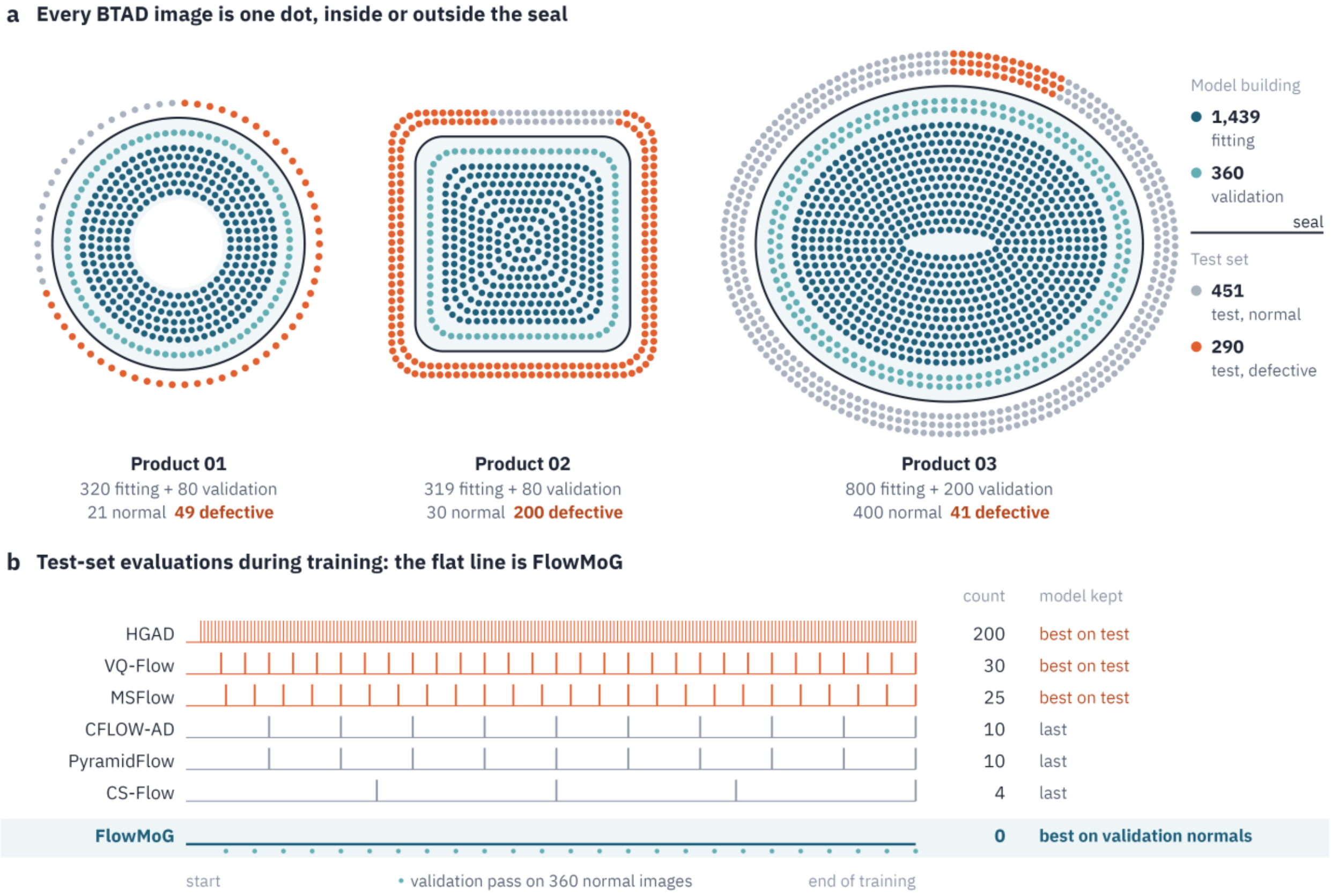

**Figure 2.** BTAD data partition and checkpoint-selection protocol. (a) Each dot represents one image: 1,439 fitting normals, 360 validation normals and 741 official test images. The line separates partitions; it does not imply that the test set remained unseen throughout development. (b) In-training test evaluations in the baseline implementations examined (CFLOW-AD and PyramidFlow: ADer implementation); orange indicates test-based selection, gray final-checkpoint retention. FlowMoG uses validation-normal NLL and makes no test evaluations during training. Our baseline reruns do not use test-based checkpoint selection. The scoring-rule revision after seed 0 and the subsequent seed replications are disclosed in Section 4.

**Primary baseline and comparison methods.** HGAD [5] is our reference architecture and primary baseline. We distinguish its published performance from two retrained configurations: HGAD-Final (formerly R3) retains the final checkpoint, whereas HGAD-Syn (formerly R4) selects a checkpoint using synthetic defects pasted onto validation normal images. Both retain the HGAD encoder, input pyramid, hierarchical prior, losses, and schedule and use an inductive, test-label-free adaptation of HGAD's likelihood–entropy map. The released HGAD training loop evaluates the official test set after each meta-epoch and saves separate checkpoints based on mean image and pixel AUROC. Its inference code uses the known category and normalization over scores from that category’s test set [32]. The published results are therefore reported for context, not as protocol-matched comparisons. Six additional flow-based methods are retrained on the common fitting partition, using their stated default settings; Table 2 reports final-checkpoint results under their native scoring rules. The fitting split is shared, but architectures, supervision assumptions, and checkpoint-selection criteria differ across methods.

**Protocol.** FlowMoG selects its checkpoint by the product-mean negative log-likelihood (NLL) on validation normals and computes inference scores using fixed normal-reference pools. Its scoring rule was revised once on validation data after the initial test evaluation of seed 0, then held fixed for seeds 1, 2, 4, and 5. The paired five-seed comparison was specified after seeds 0–2 had been evaluated and before training seeds 4 and 5; the first three seeds yielded a mean difference of 2.34 percentage points (paired $p = 0.054$). This chronology distinguishes subsequent seed replications from earlier development experiments. All seeds share the same test images; the results do not constitute independent held-out dataset replications.

**Training**. The model is trained for 25 meta-epochs, each comprising eight sub-epochs, on cached single-precision encoder features. We use batch size eight and Adam with a base learning rate of $2 \times 10^{-4}$. One run takes approximately 3.5 hours on an NVIDIA RTX 3090, with peak GPU memory of 6.65 GiB. Appendix A lists the reference configuration.

**Metrics.** We report image and pixel area under the receiver operating characteristic curve (AUROC), normalized area under the per-region overlap curve (AUPRO) integrated up to a 30% false-positive rate [36], and image and pixel average precision (AP), macro-averaged over products. AUPRO assesses region-level localization. We also report the number of defective test images scoring below the median normal test score of their product (Section 5.2). FlowMoG and HGAD results are reported as means and sample standard deviations over matched seeds 0, 1, 2, 4, and 5; a two-sided paired t-test and confidence interval describe the primary seed-wise difference. Results for six other flows are reported at seed 0 and are descriptive. Differences between percentage-valued metrics are expressed in percentage points (pp).

# 5. Results

## 5.1. Comparison with Flow-Based Detectors

**Table 2.** BTAD results with the common fitting partition. AUROC and AUPRO are percentages; FlowMoG and HGAD configurations are mean ± sample standard deviation over five matched seeds. Other methods: seed 0. Buried: number of defective images (of 290) scoring below the median normal score for their product. Bold indicates the highest reported percentage or the lowest buried count.

| Method | Venue | Image AUROC | Pixel AUROC | AUPRO | Buried ↓ |
| --- | --- | --- | --- | --- | --- |
| FastFlow [15] | arXiv 2021 | 90.77 | 92.35 | 64.32 | 30 |
| PyramidFlow [17] | CVPR 2023 | 88.65 | 95.49 | 73.37 | 53 |
| MSFlow [8] | TNNLS 2025 | 92.83 | 96.10 | 75.54 | 34 |
| CFLOW-AD [7] | WACV 2022 | 93.88 | 97.11 | 75.22 | 15 |
| CS-Flow [16] | WACV 2022 | 95.67 | 94.47 | 60.65 | 16 |
| VQ-Flow [20] | TMM 2025 | 96.28 | 96.88 | 76.52 | 13 |
| HGAD-Final [5] | ECCV 2024 | 68.62 ± 8.34 | 79.58 ± 2.09 | 34.61 ± 2.92 | 79.6 |
| HGAD-Syn [5] | ECCV 2024 | 94.63 ± 0.78 | 97.17 ± 0.42 | 79.80 ± 0.63 | 21.4 |
| FlowMoG (ours) | | **96.73 ± 0.21** | **97.73 ± 0.06** | **88.45 ± 0.14** | **3.0** |

Under their original protocols, HGAD reports 94.9% image AUROC and 98.0% pixel AUROC [5], whereas UniFlow reports 95.9% and 97.2%, respectively [21]. These published results are not directly comparable with the common-split reruns. Buried counts for FlowMoG and HGAD are means over five seeds.

FlowMoG obtains the highest reported image AUROC (96.73%), pixel AUROC (97.73%), and AUPRO (88.45%) among the flow-based configurations retrained in this study (Table 2). The largest margin over HGAD-Syn concerns region localization, with an AUPRO gain of 8.65 pp; the gain over VQ-Flow is 11.93 pp. VQ-Flow reaches 96.28% image AUROC at seed 0, illustrating the narrow image-level margins among the leading configurations. Single-seed comparisons do not establish superiority across random initializations.

FlowMoG improves image AUROC in all five matched seeds (Figure 3a), with differences ranging from 1.36 to 3.33 pp and a mean of 2.10 pp (paired 95% CI: 1.14–3.06; $p = 0.0037$). The two subsequently trained seeds yield gains of 1.90 and 1.59 pp. The seed-to-seed standard deviation decreases from 0.78 to 0.21 pp. Product 02 contributes +2.21 pp to the macro image-AUROC difference, whereas products 01 and 03 together contribute −0.11 pp (Figure 3b). AUPRO improves for all three products, and macro pixel AUROC increases by 0.56 pp. HGAD-Syn nevertheless retains higher macro image AP (by 2.02 pp) and pixel AP (by 3.20 pp), with the image AP deficit concentrated in product 03 and the pixel AP deficit driven by product 02. FlowMoG achieves these results with 4.99 million trainable flow and prior parameters, compared with 14.32 million for HGAD (Figure 3c).

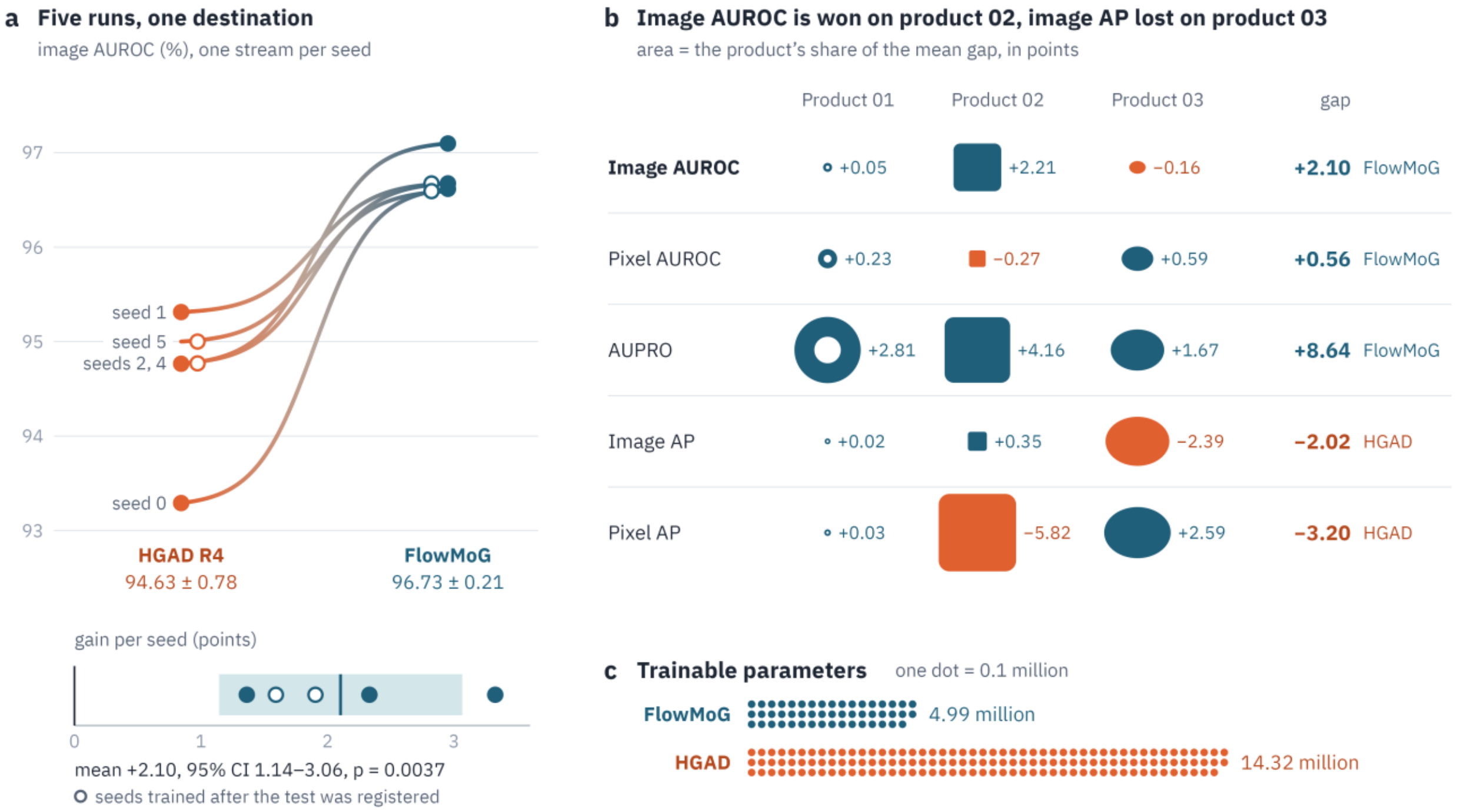

**Figure 3.** Five matched-seed comparison on BTAD with HGAD-Syn (labeled HGAD R4 in the figure). (a) Image AUROC and paired differences (FlowMoG minus HGAD-Syn); curves connect matched seeds, and open circles denote seeds 4 and 5, trained after the five-seed comparison was specified. The band denotes the paired 95% CI. (b) Product contributions to macro-averaged differences (product difference divided by three); blue favors FlowMoG, orange HGAD-Syn. Non-primary metrics are descriptive. Rounding may produce differences of 0.01 pp. (c) Trainable parameter counts exclude the shared frozen encoder; one dot represents 0.1 million parameters.

## 5.2. Fine-Grained Discrimination on Product 02

**Table 3.** Product-wise image AUROC on BTAD (%). Five-seed mean ± sample standard deviation for FlowMoG and HGAD; VQ-Flow at seed 0.

| Method | Product 01 | Product 02 | Product 03 | Mean |
| --- | --- | --- | --- | --- |
| HGAD-Final | 61.52 ± 20.65 | 74.11 ± 1.22 | 70.23 ± 8.15 | 68.62 ± 8.34 |
| HGAD-Syn | 99.84 ± 0.21 | 85.31 ± 2.73 | 98.73 ± 0.72 | 94.63 ± 0.78 |
| VQ-Flow | **100.00** | 89.65 | **99.18** | 96.28 |
| FlowMoG | **100.00 ± 0.00** | **91.94 ± 0.56** | 98.25 ± 0.22 | **96.73 ± 0.21** |

**Table 4.** Product 02: image AUROC, image average precision (AP) and AUPRO (%), five-seed mean ± sample standard deviation.

| Metric | FlowMoG | HGAD-Syn | HGAD-Final | Δ vs HGAD-Syn (pp) |
| --- | --- | --- | --- | --- |
| Image AUROC | **91.94 ± 0.56** | 85.31 ± 2.73 | 74.11 ± 1.22 | +6.63 |
| Image AP | **98.65 ± 0.11** | 97.60 ± 0.46 | 95.44 ± 0.16 | +1.05 |
| AUPRO | **77.69 ± 0.33** | 65.20 ± 1.68 | 45.23 ± 1.29 | +12.49 |

Product 02 is the least accurately detected category for FlowMoG and HGAD-Syn (Tables 3 and 4). FlowMoG increases image AUROC from 85.31% to 91.94% (+6.63 pp), AUPRO from 65.20% to 77.69% (+12.49 pp), and image AP from 97.60% to 98.65% (+1.05 pp). The image-AUROC standard deviation decreases from 2.73 to 0.56 pp. Both models obtain more than 98% image AUROC on products 01 and 03; HGAD-Syn retains a 0.48 pp advantage on product 03. The improvements are therefore category-dependent.

**Severe ranking errors.** AUROC measures the probability that a randomly chosen defective image receives a higher score than a randomly chosen normal image, with half credit for ties [37, 38]. For applications where low false-positive rates matter, full AUROC can be complemented by analysis of restricted ROC regions [39]. Particularly low-scoring defects warrant separate examination. We define a buried defect as a defective test image whose score is strictly below the median normal test score for its product. Any scalar threshold that flags such an image also flags at least half of the same-product normal test images. This count characterizes severe ranking errors retrospectively; it is not a prospective false-negative rate.

In each of five FlowMoG runs, 3 of 290 defective test images are buried, all on product 02. HGAD-Syn buries between 16 and 26 images (mean 21.4), whereas the lowest single-seed count among the other flows is 13 (Table 2). FlowMoG consequently reduces the mean buried-defect count by approximately 86% relative to HGAD-Syn. This result complements the 2.10 pp macro image-AUROC gain; it does not establish that the same three images are buried in every run.

**Detection at the empirical alarm threshold**. Figure 4 examines the relation between defect area and recall with product-specific thresholds at a nominal 5% false-alarm target (seeds 0–2). Recall increases from 13% for defects spanning 1–4 finest-grid cell areas to 93% for defects of at least 64 cell areas. The apparently high recall (82%) below one cell area reflects a different product composition: 10 of 11 defects in that bin belong to product 03, whereas all 42 defects in the 1–4 bin belong to product 02. In product 02, 99 of 200 defects are flagged in all three runs and 68 are missed in all three; 3 of 90 normal image–seed observations reach or exceed their threshold. These results reveal persistent failures at the selected operating point, which are distinct from the three severe ranking errors per seed. Defect area is associated with detection but does not by itself explain it.

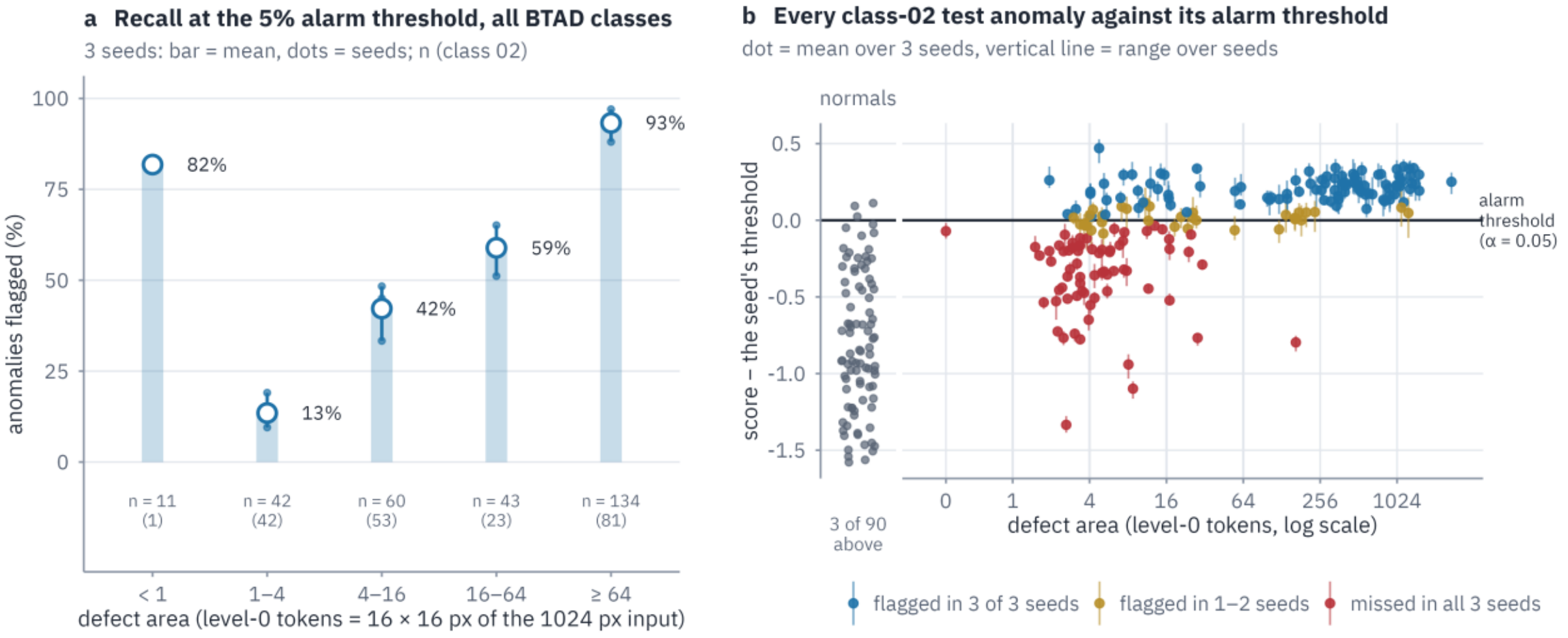

**Figure 4.** Defect size and alarm performance on BTAD (FlowMoG, seeds 0–2). (a) Recall at product-specific empirical thresholds with nominal $\alpha = 0.05$; bars show three-seed means, dots individual seeds, and numbers below the bins denote total defect counts (product-02 counts in parentheses). Areas are measured in finest-grid cell equivalents ($16 \times 16$ pixels at $1024 \times 1024$). (b) For each of 200 product-02 test defects, the dot is the mean score minus its seed-specific threshold and the line spans the three seed values; color indicates how many seeds flag the defect. One mask with zero area after resizing is shown at the zero tick. The left inset shows 90 normal image–seed observations, three at or above the threshold. These are empirical alarm results, not buried-defect counts or a guaranteed 5% false-alarm rate.

To examine latent discrimination before calibration, we apply the same exploratory readout to both trained models: the mean of the largest 5% of uncalibrated latent negative log-likelihoods. At the finest ($64 \times 64$) level, FlowMoG achieves 94.0% product-02 image AUROC versus 81.4% for HGAD-Syn in the three-seed comparison (Figure 8a). This shared-readout result indicates more discriminative fine-scale latent evidence in FlowMoG under this particular scoring rule. It is a retrospective analysis of latent evidence alone, without the local change-of-variables determinant, and does not establish that the complete likelihood model is intrinsically superior.

# 6. Analysis

## 6.1. Checkpoint Selection: Likelihood and Detection Diverge

Figure 5 shows that the fit to validation normals and defect ranking can evolve differently during training. Across the six audited HGAD trajectories on BTAD and VisA (three per dataset), the first saved checkpoint attains the highest test image AUROC and is also selected by the synthetic-defect criterion. Over five BTAD seeds, HGAD-Final achieves 68.62% image AUROC and 34.61% AUPRO, 26.01 and 45.19 pp below HGAD-Syn, respectively. The Spearman correlation between validation NLL and image AUROC across the three BTAD trajectories ranges from +0.32 to +0.90, indicating that lower NLL is associated with lower AUROC in these runs. Repeating one training run reproduces all 25 saved checkpoints bit for bit.

In our reproduction using the original HGAD training protocol on the full training set, the observed decrease from the best test-evaluated checkpoint to the final checkpoint is smaller: 3.19 pp on BTAD and 3.09 pp on VisA. Because the protocols differ in their data partitions and selection criteria, the cause of the larger decline in our retraining remains unresolved. The results show that normal-validation NLL need not select the most discriminative checkpoint for this baseline. FlowMoG selects checkpoints using validation NLL and attains a seed-to-seed image-AUROC standard deviation of 0.21 pp on BTAD.

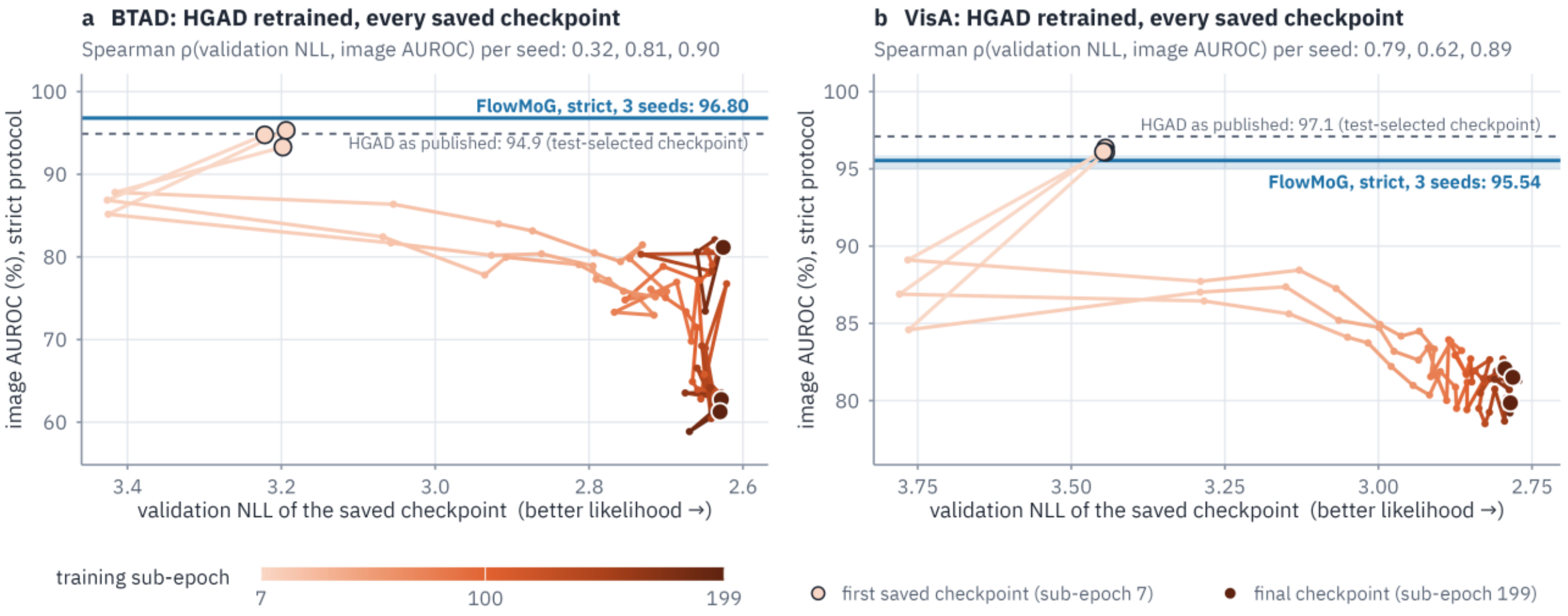

**Figure 5.** Validation likelihood and detection during HGAD retraining. Validation NLL against test image AUROC at 25 saved checkpoints in each of three runs on (a) BTAD and (b) VisA; the x-axis is reversed so that decreasing NLL appears toward the right. Color denotes training progress, with open and filled circles marking the first and final checkpoints. Spearman correlations are descriptive for the individual trajectories. Horizontal lines show FlowMoG (three-seed mean) and published HGAD results obtained by test-based selection. The checkpoint trajectories are retrospective diagnostics, not a test-based selection rule.

## 6.2. Spatial Resolution and Coupling Capacity

**Table 5.** BTAD ablations of FlowMoG over seeds 0, 1, and 2. Image AUROC (mean ± sample standard deviation), mean AUPRO (%), image-AUROC change $\Delta$ (pp), and reported paired image-bootstrap 95% intervals. The stated materiality criterion is an absolute change greater than 0.52 pp with an interval excluding zero. These are ablation-specific, three-seed results; differences calculated from rounded means may vary by 0.01 pp.

| Change from reference | Image AUROC | $\Delta$ (pp) | 95% interval | AUPRO |
| --- | --- | --- | --- | --- |
| Reference (1024 px, pointwise residual) | 96.80 ± 0.26 | – | – | 88.39 |
| *Resolution* | | | | |
| Input 512 px | 96.26 ± 0.09 | −0.54 | [−1.54, +0.39] | 79.50 |
| Input 256 px | 92.82 ± 0.13 | −3.98 | [−6.60, −1.59] | 68.61 |
| *Capacity* | | | | |
| Spatial attention conditioner (5× training time) | 96.86 ± 0.11 | +0.06 | [−0.13, +0.28] | 87.98 |
| HGAD-style conditioner (2.9× parameters) | 96.87 ± 0.06 | +0.08 | [−0.27, +0.43] | 86.10 |

| Change from reference | Image AUROC | Δ (pp) | 95% interval | AUPRO |
|---|---|---|---|---|
| 18 coupling blocks | 96.60 ± 0.12 | −0.20 | [−0.52, +0.10] | 88.34 |
| 6 coupling blocks | 96.74 ± 0.19 | −0.06 | [−0.29, +0.17] | 88.57 |
| *Class structure* | | | | |
| No mutual-information term | 95.35 ± 0.16 | −1.45 | [−2.16, −0.78] | 87.69 |
| One shared prior | 96.06 ± 0.37 | −0.73 | [−1.21, −0.27] | 87.87 |

We vary input resolution while holding the flow architecture, scoring procedure, and trainable parameter count fixed. Figure 6a illustrates the effect of spatial sampling: as the input is reduced from 1024 to 256 pixels, the synthetic product-02 validation defect in Figure 1 occupies approximately 3.9 and 0.25 finest-grid cell areas, respectively. Encoder features have larger receptive fields, but coarser sampling may still reduce the spatial detail available for localization. In the three-seed experiment (Figure 6b), AUPRO decreases by 2.72, 8.88, and 19.78 pp at 768, 512, and 256 pixels, respectively, relative to the 1024-pixel reference. At 512 and 256 pixels, product-02 image AUROC declines by 1.50 and 9.19 pp, respectively, and macro image AUROC declines by 0.54 and 3.98 pp. Most of the observed image-AUROC decrease occurs between 512 and 256 pixels. The greater sensitivity of region localization is consistent with the loss of fine-scale spatial information, although the example does not establish a universal defect-size threshold.

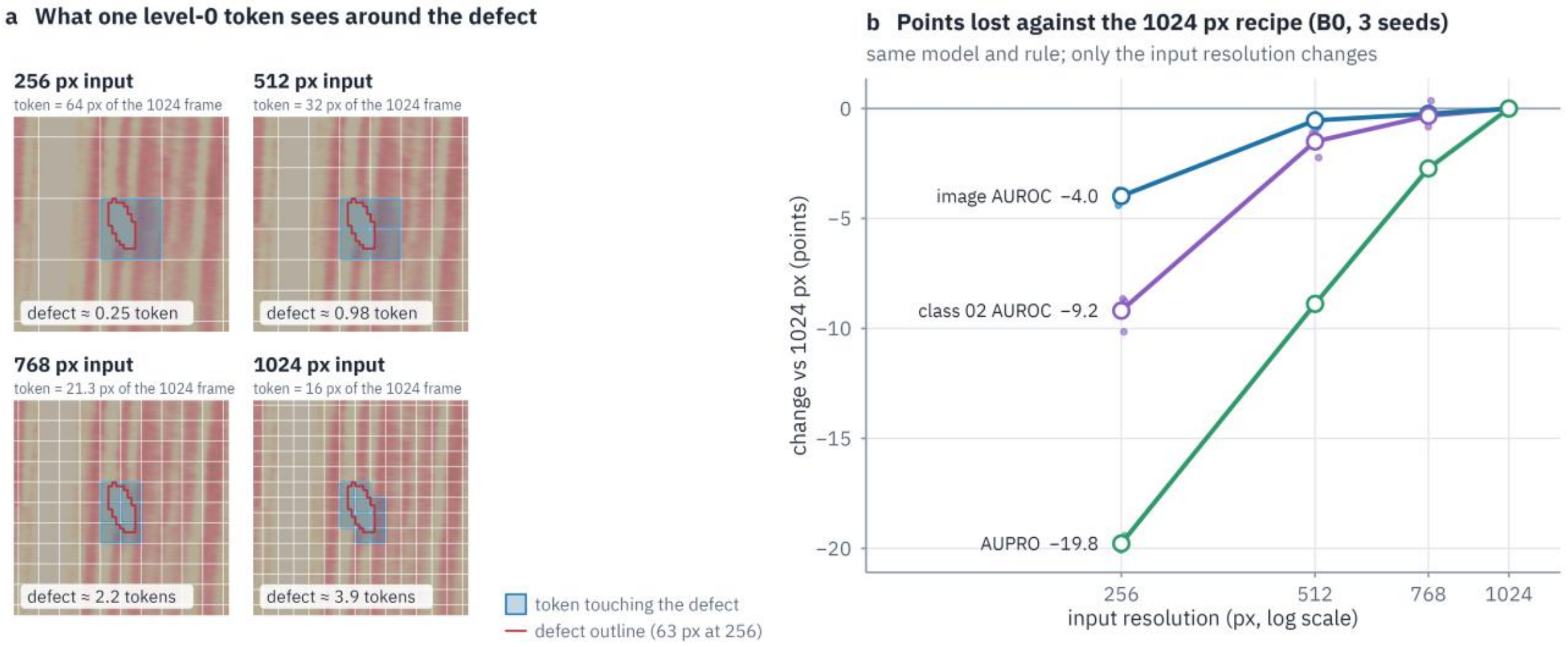

**Figure 6.** Spatial sampling and detection at different input resolutions. (a) The synthetic product-02 validation defect in Figure 1 (63 mask pixels at $256 \times 256$) is overlaid with the finest sampling grid. Its area corresponds to approximately 0.25, 0.98, 2.2 and 3.9 cell areas at input resolutions of 256, 512, 768 and 1024 pixels, respectively. Shaded cells intersect the mask; the ratios describe sampling geometry, not receptive-field size or activated-feature count. (b) Three-seed mean changes in macro image AUROC, product-02 image AUROC and AUPRO relative to 1024 pixels; small markers represent individual seeds.

The 256-pixel input reduces macro image AUROC by 3.98 pp (reported 95% interval: −6.60 to −1.59). By contrast, across the tested capacity range (2.50–14.32 million parameters), absolute image-AUROC changes are at most 0.20 pp, and all reported intervals include zero (Table 5; Figure 7). An HGAD-style conditioner adds 0.08 pp with approximately 2.9 times as many parameters, while AUPRO falls by 2.28 pp. Spatial attention adds 0.06 pp and increases cache-based training time from 3.4 to 18.0 hours. Using six or eighteen coupling blocks changes image AUROC by −0.06 or −0.20 pp, respectively. The inherited class-structure terms have larger effects: removing the mutual-information term reduces image AUROC by 1.45 pp, and using a single shared prior reduces it by 0.73 pp. Within the tested configuration, preserving spatial resolution has a larger observed effect than increasing coupling-network capacity. High-resolution flows [17], multiscale aggregation [8], and reconstruction-model scaling studies [13] already motivate resolution-aware designs; the present ablations quantify this trade-off for FlowMoG on BTAD. These comparisons neither establish equivalence between conditioners nor isolate the impact of each added training term.

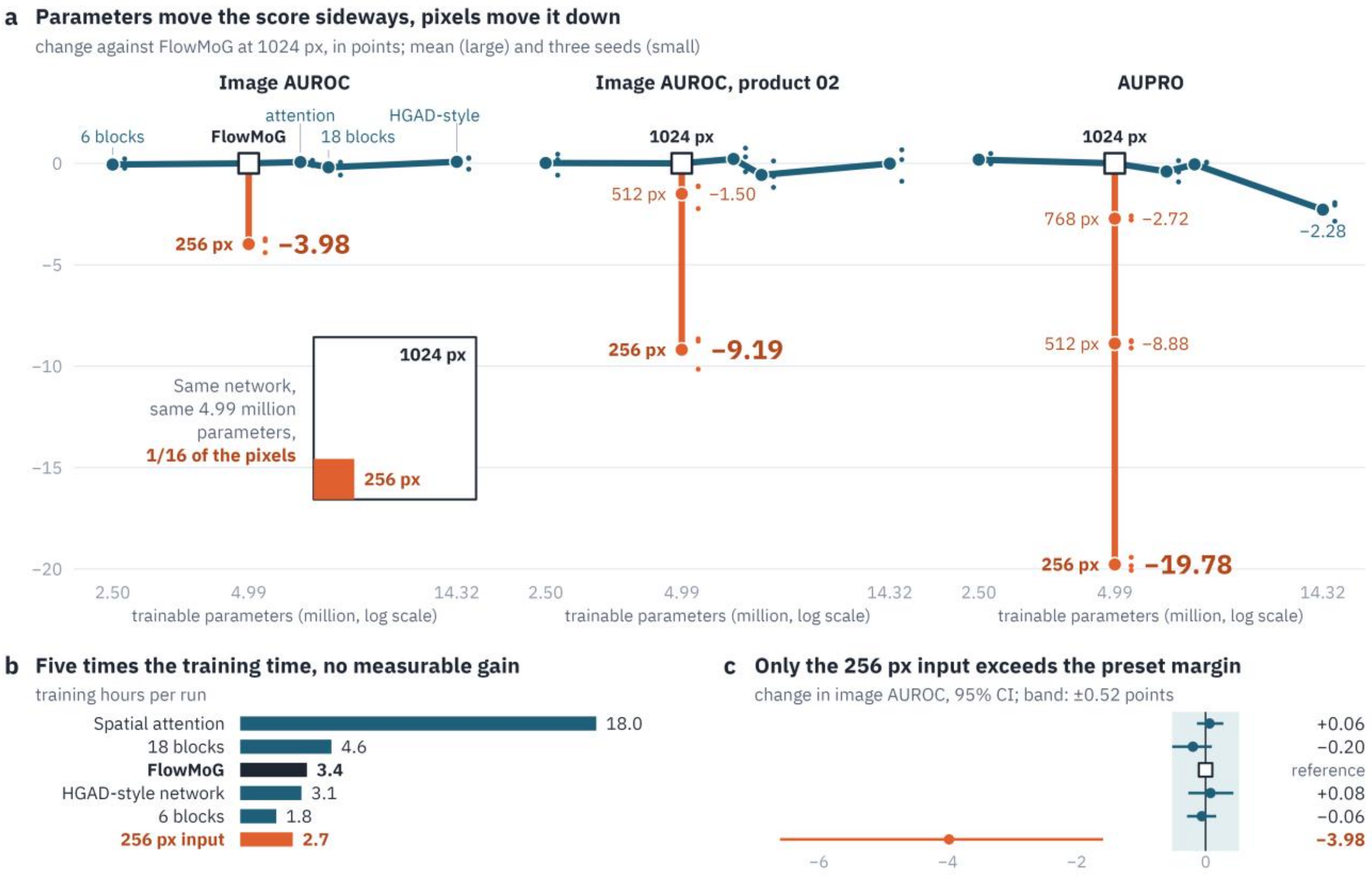

**Figure 7.** Input resolution and coupling capacity on BTAD (seeds 0–2). (a) Changes in macro image AUROC, product-02 image AUROC and AUPRO relative to the 1024-pixel reference versus trainable parameters (log scale). Blue denotes conditioner or coupling-depth changes; orange denotes resolution changes. Large markers are means and small markers are individual seeds; near-overlapping points are omitted for clarity. (b) Training hours per run using cached encoder features; timings exclude feature extraction. (c) Image-AUROC differences and reported paired bootstrap 95% intervals, with the ±0.52 pp materiality band. Of the arms shown in (c), only the 256-pixel configuration exceeds the margin with an interval excluding zero.

## 6.3. Interaction between Learned Density and Anomaly-Score Construction

**Table 6.** Cross-scoring on BTAD: five-seed mean image AUROC (%) for fixed trained models under exchanged score-map constructions. F: FlowMoG calibrated two-level map; H: adapted HGAD likelihood–entropy map. Bold indicates each model’s native score and the interaction contrasts. Positive model advantages favor FlowMoG.

| Trained model | F: Overall | H: Overall | F: Product 02 | H: Product 02 |
| --- | --- | --- | --- | --- |
| FlowMoG | **96.73** | 91.82 | **91.94** | 84.87 |
| HGAD-Syn | 93.11 | **94.63** | 84.21 | **85.31** |
| Model advantage (pp) | +3.62 | −2.81 | +7.73 | −0.44 |
| **Interaction contrast (pp)** | **6.43** | | **8.17** | |

To test the dependence of defect discrimination on score construction, we exchange scoring rules between two fixed trained models without retraining (Table 6). Let $A(M, R)$ denote image AUROC (%), where $M$ identifies the fixed model and $R$ the scoring rule. Denote the trained FlowMoG and HGAD-Syn models by $M_F$ and $M_H$, and their respective scoring rules by $R_F$ and $R_H$. The model advantage under a common scoring rule is

$$\Delta(R) = A(M_F, R) - A(M_H, R) \tag{21}$$

We quantify the model–score interaction on the AUROC scale by the difference between the two model advantages:

$$\mathcal{I} = \Delta(R_F) - \Delta(R_H) \tag{22}$$

Under the FlowMoG scoring rule, FlowMoG leads HGAD-Syn by 3.62 pp in macro image AUROC; under the adapted HGAD rule, it trails by 2.81 pp. Equation (22) therefore gives an interaction contrast of 6.43 pp (3.62 − (−2.81)). On product 02, the corresponding advantages are +7.73 and −0.44 pp, giving a contrast of 8.17 pp. This reversal in relative model ranking is the central finding of the cross-scoring experiment. The contrasts are descriptive estimates on the AUROC scale, rather than formal statistical tests of interaction.

In a separate three-seed exploratory analysis, FlowMoG achieves higher product-02 image AUROC than HGAD-Syn under 236 of 244 correlated scoring configurations (Figure 8a). Figure 8b provides a complementary fixed-model comparison under three pooling strategies. Both fixed models achieve higher product-02 mean AUROC with the FlowMoG score map under each displayed pooling strategy, with larger gains for FlowMoG. Although the configurations are correlated and cannot be treated as independent replications, this analysis indicates that FlowMoG’s fine-scale advantage under shared scoring is not confined to one selected configuration. The three-seed results should not be conflated with the five-seed values in Table 6.

Together, the experiments show that, for these trained models on BTAD, the relative discrimination achieved by a learned feature density depends on the construction of the anomaly score. Native-score comparisons alone can obscure this dependence. The experiments change the complete score construction, however, and do not isolate the individual effects of rank calibration, level selection, fusion, smoothing, or pooling.

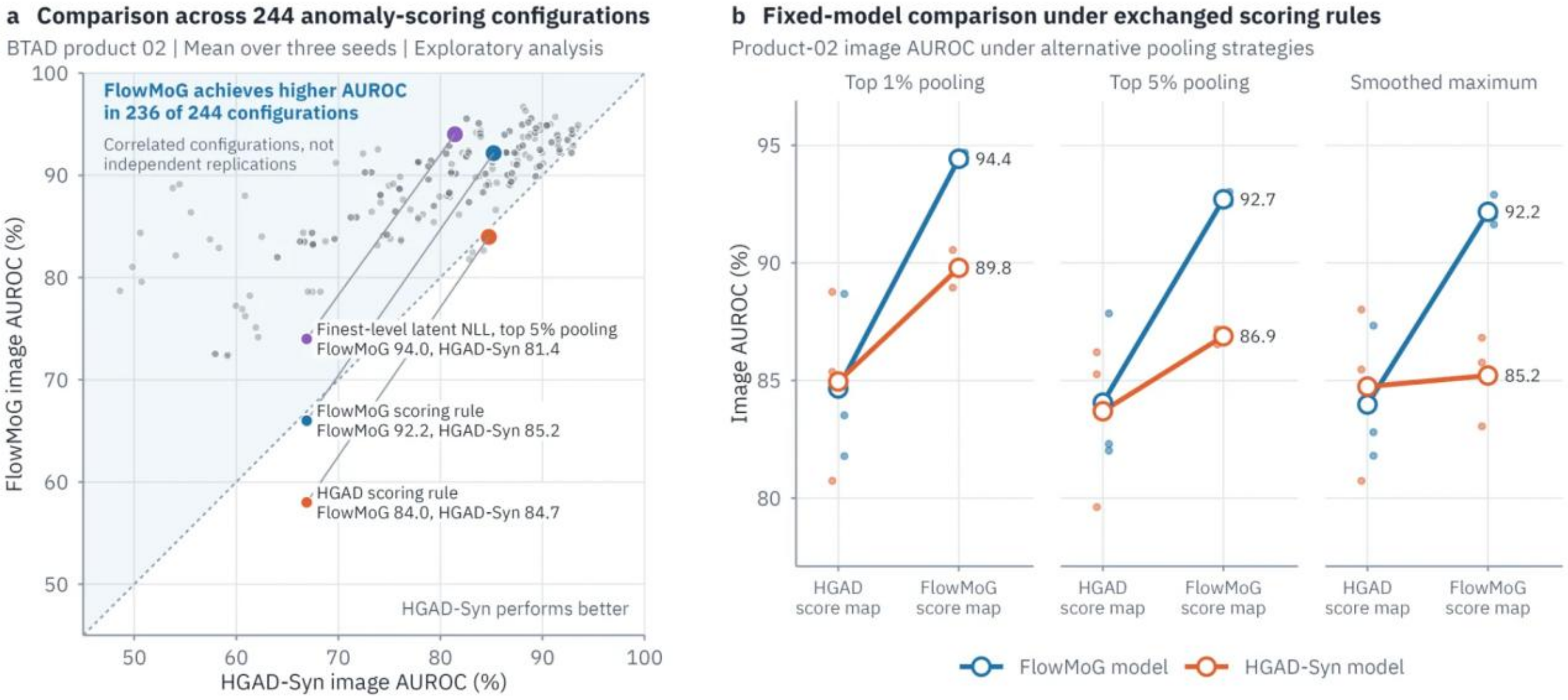

**Figure 8.** Exploratory cross-scoring on BTAD product 02 (seeds 0–2). (a) Mean image AUROC for FlowMoG versus HGAD-Syn across 244 correlated, label-free anomaly-scoring configurations. The diagonal denotes equal performance; FlowMoG achieves higher AUROC in 236 configurations. Highlighted points identify the native scoring rules and the finest-level latent NLL with top-5% pooling. (b) Score-map construction is exchanged while each trained model remains fixed, with three separate pooling strategies (top 1%, top 5%, and smoothed maximum). Large circles denote means and small dots individual seeds. The retrospective configurations are not independent statistical replications; these three-seed results complement the five-seed comparisons in Table 6.

## 6.4. Transfer of the Readout to Other Flows

**Table 7.** Transfer of the FlowMoG readout to six other flows on BTAD (seed 0). Native and transferred image AUROC (%) and their difference $\Delta$ (pp).

| Method | Native score | FlowMoG readout | $\Delta$ (pp) |
| --- | --- | --- | --- |
| VQ-Flow [20] | 96.28 | 94.68 | −1.60 |
| CS-Flow [16] | 95.67 | 94.77 | −0.90 |
| CFLOW-AD [7] | 93.88 | 94.85 | +0.97 |
| MSFlow [8] | 92.83 | 94.77 | +1.94 |
| FastFlow [15] | 90.77 | 89.87 | −0.90 |
| PyramidFlow [17] | 88.65 | 85.66 | −2.99 |

Applying the FlowMoG scoring rule to six other trained flows yields mixed results (Table 7): MSFlow and CFLOW-AD improve by 1.94 and 0.97 pp, respectively, whereas the other four methods decrease by 0.90–2.99 pp. These single-seed results provide no consistent evidence of a transferable accuracy gain. The direction of the effect varies with the trained model, reinforcing the need to evaluate scoring and density estimation together.

# 7. Discussion

## 7.1. Sources of the Observed Improvement

FlowMoG and HGAD share a frozen encoder, feature pyramid, and reference input resolution, limiting differences in their upstream spatial representation. The shared-readout experiment in Section 5.2 indicates that FlowMoG produces more discriminative finest-level latent evidence for product 02 under a specific readout. The cross-scoring experiments in Section 6.3 then show that the advantage depends on how the trained representation is converted into an anomaly score.

The change in relative image-AUROC ranking under exchanged scoring rules is the clearest evidence of a model–score interaction in this comparison. The learned density determines the likelihood evidence available to the detector, whereas the scoring rule determines how that evidence is transformed and aggregated. Because the full score construction changes, the experiment cannot attribute the reversal to rank calibration alone.

Reducing spatial sampling substantially impairs detection and localization; increasing conditioner complexity or coupling depth produces much smaller image-AUROC changes in the tested BTAD configuration. The compact residual conditioner substantially reduces trainable parameters, and the image-reduced likelihood penalty changes the gradient allocation across spatial locations. Further factorial ablations are needed to establish the individual contributions and interactions of the training modifications.

## 7.2. From Exact Feature Likelihood to Calibrated Anomaly Evidence

Normalizing flows evaluate tractable feature-space likelihoods through invertible transformations and exact volume corrections. Nevertheless, the checkpoint and cross-scoring experiments in Sections 6.1 and 6.3 show that better fit to validation normal features need not translate into better anomaly discrimination.

FlowMoG interprets local negative log-likelihoods relative to product-specific and level-specific normal-reference distributions. The empirical rank transformation preserves the raw-score ordering within a fixed pool, apart from ties introduced by rank discretization. Its quantile scale facilitates aggregation of relative local evidence across levels without guaranteeing comparable null distributions for the fused scores.

For these BTAD models, using the same feature likelihoods with different score constructions changes defect ranking. This complements the resolution experiment: coarser spatial sampling can diminish the evidence available before any score aggregation takes place.

These findings do not establish that rank calibration universally improves anomaly detection. Mixed readout-transfer results (Section 6.4), the negative VisA comparison, and observed threshold instability delimit the conclusions. The value of the proposed score construction depends on the trained representation, scoring choices, and evaluated data.

## 7.3. Engineering Relevance of the Tail Metrics

Global AUROC averages over the entire range of false-positive rates [37, 38]. The substantial reduction in severe ranking errors in FlowMoG provides additional evidence about the lower tail of defective-image scores. At the nominal 5% operating point, Figure 4 also reveals persistent misses on product 02, especially among small defects. A separate concern is that a pooled alarm threshold may achieve an acceptable aggregate false-alarm rate while imposing a high rate on one product (Appendix C). We recommend reporting product-level and operating-point metrics alongside macro averages when assessing unified industrial detectors.

## 7.4. Evaluation Protocol and Reproducibility

The released HGAD training loop retains checkpoints using repeated test evaluations [32], whereas our reruns use final checkpoints or validation-based selection. Such protocol differences matter for comparisons [29, 30]. Our development history includes a disclosed scoring-rule revision after seed 0 and subsequent seed replications. The paired interval reflects variation across training seeds on a shared test set, not generalization across factories or unseen datasets. Standardized benchmark implementations [40] and prospective evaluation on a previously unused test set, with scoring and checkpoint selection locked in advance, would provide stronger confirmation.

## 7.5. Efficiency and Deployment

The reference FlowMoG model serves three BTAD products with 4.99 million trainable flow and prior parameters, trains in approximately 3.5 hours on one RTX 3090 using cached encoder features, and infers product identity without test-time labels. The smaller trainable model is favorable for storage and maintenance; it does not by itself establish improved inference latency or end-to-end computational cost. Deployment requires latency and throughput measurements, monitoring of routing accuracy and normal-score drift, and validation of product-specific alarm thresholds under representative production conditions.

## 7.6. Position among Flow Detectors

The comparison on BTAD is promising within the studied flow-based configurations. Foundation-model reconstruction detectors remain strong competitors: Dinomaly2 [13] attains 97.78% image AUROC at seed 0 on the same partition, and the modified FlowMoG configuration on VisA remains below HGAD-Syn (Appendix C). AFR [22] and ReFP-AD [23] provide relevant future comparisons: the former standardizes flow-matching residuals and the latter preconditions an energy-based model. These results motivate testing FlowMoG on additional datasets and stronger feature extractors under a common, prospectively specified protocol.

# 8. Conclusion

We introduced FlowMoG, a unified normalizing-flow detector combining a hierarchical Gaussian mixture prior, compact residual coupling, an image-reduced likelihood penalty, and product-conditioned rank calibration. On BTAD, FlowMoG achieves 96.73% image AUROC, 97.73% pixel AUROC, and 88.45% AUPRO over five matched training seeds, with approximately 65% fewer trainable flow and prior parameters than HGAD. Relative to HGAD-Syn, FlowMoG improves product-02 image AUROC by 6.63 pp and AUPRO by 12.49 pp, and reduces the mean buried-defect count across BTAD by approximately 86%.

Two observations extend beyond the headline accuracy metrics. First, exchanging scoring rules between fixed trained models reverses their relative image-AUROC ranking, yielding interaction contrasts of 6.43 pp overall and 8.17 pp on product 02. In this comparison, the learned representation and its scoring rule jointly determine anomaly discrimination. Second, reducing input resolution from 1024 to 256 pixels lowers macro image AUROC by 3.98 pp and AUPRO by 19.78 pp; the tested capacity changes alter image AUROC by at most 0.20 pp in either direction. These experiments identify fine-scale spatial sampling as a more consequential design factor than additional coupling capacity within the investigated setting.

These experiments support evaluating spatial sampling, density estimation, and anomaly-score construction jointly in normalizing-flow detectors. Lower macro average precision on BTAD, mixed readout transfer, the negative VisA comparison, threshold instability, and the disclosed development history delimit the scope of the conclusions. Prospective evaluation on independent data and controlled component-level ablations are needed to establish their generality.

# Data and Code Availability

The BTAD [14] and VisA [35] datasets are publicly available from their respective dataset providers. The implementation, experiment-specific split manifests, trained checkpoints, and evaluation scripts are not publicly available with this version of the preprint.

# Appendix A. Implementation Details

**Table A1.** Reference FlowMoG configuration for BTAD.

| | |
|---|---|
| Encoder | EfficientNet-B6 (Noisy Student), stage 3, frozen; 39.4M parameters |
| Inputs | 1024, 512, 256 px (bicubic resize of the shorter side, center crop) |
| Feature maps | $200 \times 64^2$, $200 \times 32^2$, $200 \times 16^2$ |
| Flow per level | 12 affine-coupling blocks, clamp 1.9, 256-d sinusoidal code |
| Conditioner | 356 → 128, LayerNorm, residual GELU MLP, zero-init 128 → 200 |
| Prior | 3 products × (1 main center + 9 offsets) per level |
| Trainable parameters | 4,988,691 (flows 4,970,592; priors 18,099) |
| Optimization | Adam ($\beta_1 = 0.95$, $\beta_2 = 0.99$), rate $2 \times 10^{-4}$, centers 3 ×, 2-epoch warm-up, cosine |
| Schedule | 25 meta-epochs × 8 sub-epochs, batch 8, cached float32 features |
| Checkpoint | minimum product-mean validation NLL |
| Validation roles | 40% normal-reference pool; 30% synthetic-defect development; 30% threshold reference. Checkpoint selection uses all validation normals. |
| Cost | 68.0 GFLOPs per image (reported); approximately 3.5 h training; 6.65 GiB peak GPU memory (RTX 3090) |

**Table A2.** Trainable parameters per 200-channel coupling block, including global affine parameters.

| Operation | FlowMoG | HGAD |
|---|---|---|
| Input layer | 45,696 (356 → 128) | 254,184 (356 → 712) |
| LayerNorm | 256 | – |
| Residual MLP | 65,920 | – |
| Output layer | 25,800 (128 → 200) | 142,600 (712 → 200) |
| Global scale and shift | 400 | 400 |
| Block total | 138,072 | 397,184 |

**Reference form of the HGAD losses.** For readability, omit the feature-level index and let the main-center mixture weights be $\pi_k$ with $\sum_k \pi_k = 1$. Write $d_k(z) = -\| z - \mu_k \|_2^2/2$ and let $\varphi(z; \mu, I)$ be a unit-covariance Gaussian density. The main-center posterior is

$$r_k(z) = \frac{\pi_k \exp d_k(z)}{\sum_h \pi_h \exp d_h(z)} \tag{A1}$$

The reference inter-class likelihood is the negative log-density of the main-center mixture, with the local determinant $j$ included. The mutual-information term in the maximization convention is

$$\mathcal{L}_g = \mathbb{E}(-\log \sum_h \pi_h \, \varphi(z; \mu_h, I) - j), \qquad \mathcal{L}_{mi} = \mathbb{E}(\log r_k(z) - \log \pi_k) \tag{A2}$$

The latter follows from $I(K; Z) = \mathbb{E}\big(\log p(K \mid Z) - \log p(K)\big)$ when the posteriors and marginals are the corresponding joint-distribution probabilities. HGAD uses its model posterior and class weights to form the negative of this objective [5, Eq. (8)]. Define the distance-based assignments $s_h(z) = \exp d_h(z) / \sum_v \exp d_v(z)$. The entropy and intra-class likelihood terms have the reference forms

$$\mathcal{L}_e = \mathbb{E}\big(-\sum_h s_h(z) \log s_h(z)\big), \tag{A3}$$

$$\mathcal{L}_{intra} = \mathbb{E}(-\log \sum_m \omega_{km} \, \varphi(z; \mathrm{SG}(\mu_k) + \delta_{km}, I) - j), \tag{A4}$$

where $\mathrm{SG}$ denotes stop-gradient, following HGAD [5, Eqs. (9)–(10)]. The expectations describe normal training features and their labels where needed; the formulas display the reference likelihoods before implementation-specific channel and batch reductions. Such reductions and constants must be retained consistently when reproducing nonlinear penalties. Equation (11) uses the positive mutual-information convention, hence the negative coefficient in the minimized objective.

# Appendix B. Derivations

B.1 Local Change of Variables and Routing. Each coupling block transforms channels at a spatial position using its retained channels and fixed positional code. Global affine parameters act per channel, and the permutation has unit absolute determinant. Consequently, the feature-map Jacobian is block diagonal over positions, with local blocks $J_{lq}$:

$$Df_\ell(F_\ell) = \mathrm{diag}\left(J_{\ell 1}, \ldots, J_{\ell T_\ell}\right), \qquad \log|\mathrm{det} Df_\ell(F_\ell)| = \sum_{q=1}^{T_\ell} \log\left|\mathrm{det} J_{\ell q}\right| = \sum_{q=1}^{T_\ell} j_{\ell q} \tag{B1}$$

For a single coupling sub-transformation, $y'_1 = v_1$ and $y'_2 = v_2 \odot \exp\left(s(v_1, P_q)\right) + t(v_1, P_q)$. With the positional code fixed, its Jacobian is block triangular:

$$D_v y' = \begin{pmatrix} I & 0 \\ \partial y'_2 / \partial v_1 & \mathrm{diag}(\mathrm{exp} s) \end{pmatrix}.$$

Its determinant is $\exp(\sum_c s_c)$. The subsequent global affine scaling contributes $\prod_c \rho_c$, and the fixed permutation contributes an absolute determinant of one. The chain rule for compositions of invertible maps therefore gives the sum of log-scales in (8).

For a fixed input and flow, $j_{lq}$ is independent of $k$. Adding the determinant to the conditional latent log-density shifts each candidate routing score by the same value. Thus

$$\underset{k}{\mathrm{argmax}} \sum_\ell \frac{1}{C T_\ell} \sum_q \left[\log p_\ell(z_{\ell q} \mid k) + j_{\ell q}\right] = \underset{k}{\mathrm{argmax}} \sum_\ell \frac{1}{C T_\ell} \sum_q \log p_\ell(z_{\ell q} \mid k) \tag{B2}$$

B.2 Proposition 1: Penalty Gap and Gradient Allocation. Strict convexity of softplus and Jensen’s inequality give

$$\mathcal{L}_z^{tok} - \mathcal{L}_z^{img} = \frac{1}{T} \sum_q \mathrm{softplus}(-a_q) - \mathrm{softplus}(-\overline{a}) \geq 0 \tag{B3}$$

The second derivative of softplus is $\sigma(x)\sigma(-x) \leq 1/4$. Taylor’s theorem around $-\overline{a}$ bounds the contribution of each quadratic remainder by $(a_q - \overline{a})^2/8$. The first-order terms cancel when averaged, yielding

$$0 \leq \mathcal{L}_z^{tok} - \mathcal{L}_z^{img} \leq \frac{1}{8} \cdot \frac{1}{T} \sum_q (a_q - \overline{a})^2 \tag{B4}$$

Equation (14) gives the ratio of the derivatives at two positions. For the token-level penalty, the ratio is greater than one if $a_q < a_{q'}$; for the image-reduced penalty, it is one. This comparison concerns differentiation with respect to local log-densities, not the full network parameter gradients.

$$\frac{\partial \mathcal{L}_z^{tok} / \partial a_q}{\partial \mathcal{L}_z^{tok} / \partial a_{q'}} = \frac{\sigma(-a_q)}{\sigma(-a_{q'})}, \qquad \frac{\partial \mathcal{L}_z^{img} / \partial a_q}{\partial \mathcal{L}_z^{img} / \partial a_{q'}} = 1 \tag{B5}$$

B.3 Proposition 2: Rank Invariance and Conditional Reference Law. If $g$ is strictly increasing, the ordering of the reference and test scores is preserved, including ties:

$$R(g(u)) = \#\{i: g(u_i) \leq g(u)\} = \#\{i: u_i \leq u\} = R(u) \tag{B6}$$

Assume the test score and the $n$ reference scores are exchangeable and almost surely distinct. Then the test score is equally likely to occupy each of the $n + 1$ positions in their joint ordering. Its rank count is uniform:

$$\Pr\{R = r\} = \frac{1}{n+1}, \qquad r = 0,1, \ldots, n \tag{B7}$$

Because the calibrated quantile increases strictly with the rank count, the probability of reaching the quantile indexed by $j$ equals $\Pr(R \geq j) = (n + 1 - j)/(n + 1)$, which proves (20). This result is marginal for a single exchangeable score; no independence of calibrated positions or feature levels is claimed.

B.4 Empirical Thresholds. Suppose the scoring function is fixed independently of the threshold reference set, and $n$ reference-normal image scores and one new normal image score are exchangeable. The split-conformal threshold $\tau$ at the $\lceil (n+1)(1-\alpha) \rceil$-th order statistic (infinite if the index exceeds $n$) satisfies (B8) [27, 28]. In the reported FlowMoG protocol, checkpoint selection also uses these normal observations; the evidence of distribution shift in Appendix C further limits the applicability of the exchangeability assumption. We therefore treat the thresholds as empirical operating points.

$$\Pr\{S(x) > \hat{\tau}\} \leq \alpha, \qquad \hat{\tau} = S_{(\lceil (n+1)(1-\alpha) \rceil)} \tag{B8}$$

For $m = \lceil (n+1)(1-\alpha) \rceil \leq n$, the event $S(X) > \tau$ requires the new score to occupy a joint rank greater than $m$. Under exchangeability, with ties treated conservatively, its probability is at most $(n+1-m)/(n+1) \leq \alpha$. The threshold of infinity when $m > n$ has zero exceedance probability.

# Appendix C. Negative Results and Limitations

We report additional results to characterize the limits of the proposed method (Figure C1).

**VisA.** The modified FlowMoG configuration fuses EfficientNet-B6 and DINOv2 [41] features and reaches $95.54 \pm 0.48\%$ image AUROC over three seeds, below HGAD-Syn ($96.18 \pm 0.15\%$; paired $p = 0.10$). VQ-Flow reaches 96.85% and Dinomaly2 reaches 99.20%, both at seed 0. The paired test does not establish equivalence. This experiment does not support an accuracy improvement on VisA or generalization of the BTAD advantage.

**Average precision on BTAD**. Product 03 contains 400 normal and 41 defective test images. High-scoring normal images precede some defects, lowering FlowMoG’s image AP to 84.08%, compared with 91.25% for HGAD-Syn, despite relatively close image AUROC values (98.25% and 98.73%). FlowMoG also has lower macro pixel AP, driven by product 02. These results indicate that improvements in AUROC and region overlap need not coincide with improvements in precision.

**Thresholds**. For product 03, thresholds estimated from separate product reference pools yield observed false-alarm rates of 5.2–10.2% at a nominal 5% target. Normal validation and test scores show evidence of distribution shift (reported Kolmogorov–Smirnov $p \leq 0.009$). A pooled threshold yields 2.4–3.5% false alarms overall but 13–20% for product 02. The results illustrate why the idealized exchangeability and calibration assumptions should not be taken for granted.

**Readout transfer and development history**. The six single-seed transfer experiments show no consistent gain (Table 7). The scoring rule was revised once after the initial seed-0 test evaluation (Section 4), and the cause of the HGAD-Final performance decline remains unresolved. The FastFlow VisA run (54.84% image AUROC) is excluded from interpretation pending an implementation audit. No independent untouched test dataset is available to confirm the BTAD findings.

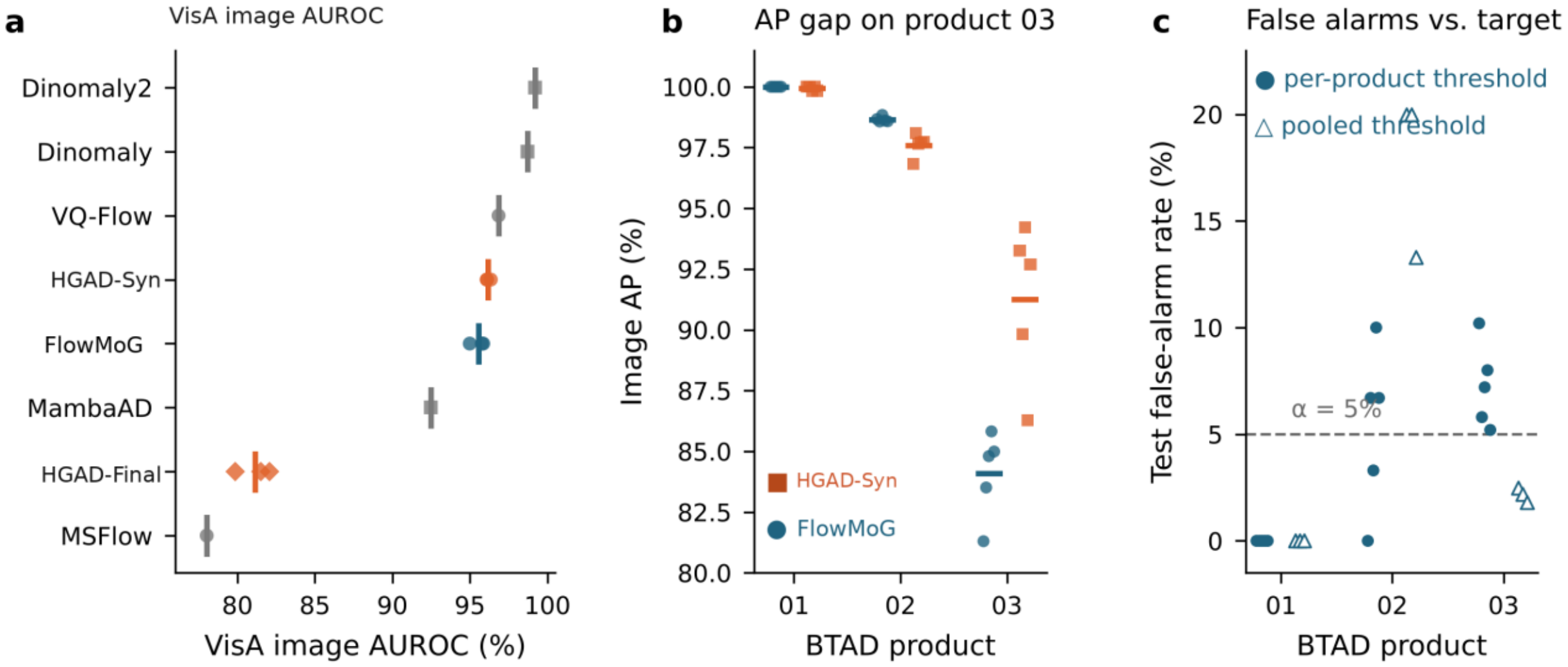

**Figure C1.** Limitations. (a) VisA image AUROC: modified FlowMoG (EfficientNet-B6 with DINOv2 feature fusion, three seeds) attains 95.54%, compared with 96.18% for HGAD-Syn and higher single-seed results for Dinomaly and Dinomaly2. (b) Product-wise BTAD image AP over five seeds; product 03 accounts for most of the deficit to HGAD-Syn. (c) Observed test false-alarm rates for product-specific and pooled thresholds at a nominal 5% target; the dashed line marks that target. Product-specific thresholds do not guarantee its attainment, and pooling disproportionately increases false alarms on product 02.